\PassOptionsToPackage{hyphens}{url}
\PassOptionsToPackage{most}{tcolorbox}
\PassOptionsToPackage{numbers,sort&compress}{natbib}
\documentclass[11pt]{article}

\let\standardaddcontentsline\addcontentsline
\usepackage[preprint]{arxiv}
\let\addcontentsline\standardaddcontentsline
\usepackage{times}
\usepackage[T1]{fontenc}
\usepackage{graphicx}
\usepackage{microtype}
\usepackage{amsmath,amssymb,amsfonts}
\usepackage{booktabs}
\usepackage{multirow}
\usepackage{algorithm}
\usepackage{algorithmic}
\usepackage{placeins}
\usepackage{xurl}
\usepackage{tabularx}
\usepackage{xcolor}
\newcommand{\sys}{S\textsuperscript{2}Ctrl}
\newcommand{\method}{\sys}

\hypersetup{
  pdftitle={S2Ctrl: Speculative Steering for Non-Blocking VLA Control},
  pdfauthor={Chujie Wang, Yuhao Pan, Sibo He, Zien Wang, Wenchao Xu, Xi Chen, Chu He}
}

\newcommand{\correspondenceemail}{chujie@whu.edu.cn}
\newcommand*{\projectpageurl}{https://chujie-wang.github.io/S2Ctrl/}
\newcommand{\abstractcontacts}{\par\medskip
  \noindent{\small
    \ifx\projectpageurl\empty
      \begin{tabularx}{\linewidth}{@{}l@{\qquad}X@{}}
        \textbf{Contact:} &
        \href{mailto:\correspondenceemail}{\texttt{\correspondenceemail}}
      \end{tabularx}
    \else
      \begin{tabularx}{\linewidth}{@{}l@{\qquad}X@{}}
        \textbf{Contact:} &
        \href{mailto:\correspondenceemail}{\texttt{\correspondenceemail}} \\
        \textbf{Project Page:} & \expandafter\url\expandafter{\projectpageurl}
      \end{tabularx}
    \fi
  }\par
}

\title{S$^2$Ctrl: Speculative Steering for Non-Blocking VLA Control}

\author{
\normalfont
Chujie Wang$^{1,*}$ \quad Yuhao Pan$^{2,*}$ \quad Sibo He$^{3,*}$ \quad Zien Wang$^{2}$\\
\normalfont
Wenchao Xu$^{2}$ \quad Xi Chen$^{1,\dagger}$ \quad Chu He$^{1,\dagger}$\\[4pt]
\normalfont\small
$^{1}$Wuhan University \quad $^{2}$The Hong Kong University of Science and Technology \quad $^{3}$Xidian University\\[2pt]
\normalfont\small
$^{*}$Equal contribution. \quad $^{\dagger}$Corresponding authors.
}

\begin{document}
\fancypagestyle{firstpage}{
  \fancyhf{}
  \rhead{\small\textcolor[HTML]{4D4D4D}{\today\quad Preprint}}
  \cfoot{\thepage}
  \renewcommand{\headrulewidth}{0.4pt}
}

\maketitle
\vspace{-4mm}

\makeatletter
\let\old@mktitle\@maketitle
\makeatother

\begin{abstract}
General-purpose vision-language models (VLMs) offer strong semantic understanding and reasoning, yet their high inference latency and potential for harmful interventions limit their deployment in real-time robot control. We introduce \method{}, a speculative steering framework for non-blocking vision-language-action (VLA) control. While the VLA continuously executes actions, \method{} employs an independent VLM for asynchronous lookahead reasoning and a lightweight Cross-Temporal Semantic Alignment (CTSA) module to selectively apply external steering signals based on the current execution state. With both foundation models frozen, \method{} trains only 1.71M parameters, enabling concurrent reasoning and execution without blocking the control loop. Across 10,000 paired episodes on LIBERO and LIBERO-Pro, \method{} improves the average success rate of $\pi_{0.5}$ by 3.31 percentage points over four perturbation types and by 7.15 points under position and task perturbations. On standard LIBERO, it maintains comparable in-distribution performance. Ablation studies further show that CTSA reduces harmful interventions by 90.4\%. Moreover, \method{} transfers across VLMs and VLA implementations without retraining, offering a lightweight, non-blocking, and transferable paradigm for coordinating independently pretrained VLMs and VLAs.
\abstractcontacts
\end{abstract}

\section{Introduction}
\label{sec:intro}

\begin{figure*}[t]
    \centering
    \includegraphics[width=\textwidth]{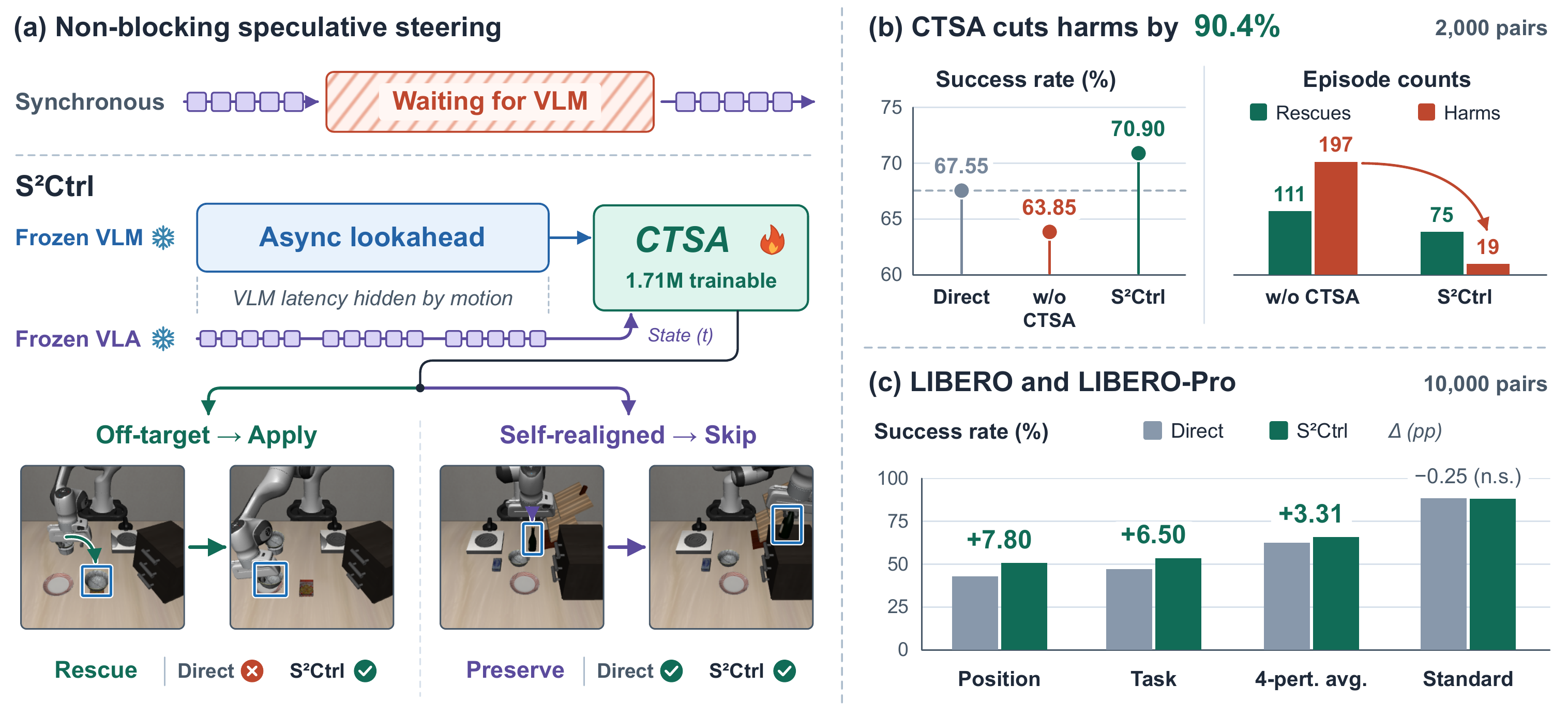}
    \caption{\textbf{Speculative steering in \sys{}.} \textbf{(a)} The VLM locates task objects while the VLA acts; CTSA decides whether to intervene at execution time. \textbf{(b)} On 2,000 ablation pairs, removing CTSA increases harms from 19 to 197 and drops success below Direct, whereas CTSA cuts harms by 90.4\%. \textbf{(c)} The largest gains occur under Position and Task perturbations.}
    \label{fig:teaser}
\end{figure*}

A robot can begin reasoning about a correction before it knows whether it will need one. Consider a robot reaching for a cup. As the gripper approaches the handle, a vision-language model (VLM) can already assess the approach and prepare a correction. By the time the next action is due, the gripper may still be off target, or the robot may have realigned the gripper on its own. In the first case, having a correction ready can save the grasp. In the second, applying it can cause the very failure it was meant to prevent.

This distinction opens up an opportunity for collaboration between general-purpose VLMs~\citep{vaswani2017attention,radford2021clip,beyer2024paligemma,bai2025qwen25vl} and independently pretrained vision-language-action models (VLAs)~\citep{brohan2023rt2,black2024pi0}. Modern VLAs such as $\pi_{0.5}$ can execute complex manipulation skills~\citep{pi2025pi05,chi2023diffusionpolicy,zhao2023act,ghosh2024octo,pan2026worldtowristtaskconditionedfuturewrist}, yet their performance can deteriorate when object positions or task requirements change~\citep{zhou2025liberopro,fei2025liberoplus,liu2026vls}. Recent advances in hierarchical control, agentic planning, and online correction show how external reasoning can extend the capabilities of robot policies~\citep{ahn2022saycan,driess2023palme,huang2023voxposer,shi2025hirobot,zhang2026harnessvla,li2026spotter}. We ask how two frozen models can collaborate continuously while the VLA retains the freedom to act at its own pace.

Classical agent paradigms such as ReAct~\citep{yao2023react} interleave reasoning and acting in a sequential decision loop. In robotic manipulation, however, physical execution itself provides a valuable window for computation. Prior work on asynchronous inference and speculative execution demonstrates the benefits of overlapping reasoning with motion~\citep{black2025rtc,tang2025vlash,chen2026ravel,wang2026dash,qian2026specrua}. This creates a fundamental tension. The same motion that hides inference latency can also render a steering signal obsolete. As the robot continues to act, it may independently resolve the very problem that prompted the intervention. How can we exploit the benefits of early reasoning while preserving the ability to intervene selectively?

We introduce \method{}, a speculative steering framework for non-blocking VLA control (Figure~\ref{fig:teaser}). Its central idea is to reason early and decide at execution time. While the VLA executes its current actions, the VLM asynchronously prepares candidate steering signals for subsequent decisions. At each decision point, a lightweight Cross-Temporal Semantic Alignment (CTSA) module aligns available steering signals with the current execution state and determines whether to apply them. This design allows the VLA to operate continuously without waiting for VLM inference. Both foundation models remain frozen, with only 1.71M trainable parameters in CTSA.

Our experiments reveal a striking consequence of this design. Rescuing more failures can coincide with lower overall success. On a 2,000-episode paired ablation subset, removing CTSA and directly applying available steering signals increases rescues among intervened episodes from 75 to 111, yet harmful outcomes rise from 19 to 197. Overall success drops from 70.90\% to 63.85\%, below the unassisted VLA's 67.55\%. By selectively applying these signals, CTSA reduces harmful interventions by 90.4\% and turns a net loss into a gain over the original policy. At nearly identical intervention rates, \sys{} achieves seven times as many net rescues as a geometry-only gate trained on the same counterfactual outcomes (56 vs.\ 8).

Our contributions are threefold.
\begin{itemize}
    \item \textbf{Speculative steering.} We decouple steering signal generation from intervention decisions, enabling independently pretrained VLMs and VLAs to collaborate without placing VLM inference on the critical path of control.
    \item \textbf{Cross-temporal alignment.} We introduce a lightweight CTSA module that learns when earlier steering signals should influence current actions, and demonstrate how selective steering balances failure recovery with the preservation of existing policy capabilities.
    \item \textbf{Generalization and skill preservation.} Across 10,000 paired episodes on LIBERO~\citep{liu2023libero} and LIBERO-Pro~\citep{zhou2025liberopro}, \sys{} improves average success by 3.31 percentage points over four perturbation types. Our ablations show that most of the benefit of selective steering comes from preserving existing policy skills, and the same frozen CTSA transfers across VLMs and VLA implementations without retraining.
\end{itemize}

\section{Related Work}
\label{sec:related}

\paragraph{From robot policies to agentic control.}
A central design choice in robot manipulation is how to divide responsibility for reasoning and action. OpenVLA and $\pi_{0.5}$ learn visuomotor policies from robot demonstrations and large-scale vision-language pretraining~\citep{kim2025openvla,pi2025pi05}. World-action models such as OpenWAM draw on video generation to learn how actions shape future observations~\citep{wang2026openwam,pan2026worldtowristtaskconditionedfuturewrist}. Robot-use agents (RUAs) place a general-purpose reasoning model in the control loop. PEAR and PEAR-Go use reinforcement learning to train such models to issue end-effector commands directly from observations and instructions~\citep{tang2026pear,chen2026peargo}. A complementary line of work gives reasoning models a coordinating role. Hi Robot translates open-ended instructions into subtasks~\citep{shi2025hirobot}, Harness VLA composes a frozen VLA with analytic control primitives~\citep{zhang2026harnessvla}, and RoboHarness routes subtasks among heterogeneous policies~\citep{huang2026roboharness}. In \sys{}, the VLA retains primary control, while an independent VLM asynchronously proposes candidate steering signals. Both foundation models remain frozen. We train only the interface that determines when these signals should influence the policy.

\paragraph{Asynchronous and speculative inference.}
Robots can use the time spent executing one action to prepare for the next. Real-Time Chunking generates the next action chunk while the current one executes~\citep{black2025rtc}. RAVEL and DASH introduce asynchrony within VLA policies by decoupling vision-language encoding from action generation and incorporating fresh observations~\citep{chen2026ravel,wang2026dash}. While asynchrony determines which computations can overlap, speculation determines what to prepare before the next decision is known. Speculative decoding drafts tokens for a target model to verify~\citep{leviathan2023speculative}. SpecRUA anticipates follow-up tool calls during robot motion, with the target LLM retaining final authority over physical actions~\citep{qian2026specrua}. \sys{} prepares \emph{steering signals the robot may never need}. The VLA remains free to act independently, keeping VLM inference off the critical path of control.

\paragraph{Policy steering and selective intervention.}
The need for intervention and the usefulness of a particular correction are distinct. If a gripper overshoots its target, it still needs a correction, but the required direction has reversed. Vision-Language Steering (VLS) guides action denoising through VLM-generated differentiable rewards and adapts guidance strength using execution feedback~\citep{liu2026vls}. Spotter monitors an embodied policy in parallel and temporarily takes over execution through VLM-generated motion primitives upon error confirmation~\citep{li2026spotter}. ACRO learns when and where to resume a fixed policy along its past trajectory~\citep{lee2026acro}, while UniIntervene detects stalled exploration and initiates recovery during reinforcement learning~\citep{deng2026uniintervene}. In \sys{}, CTSA estimates the utility and risk of a \emph{specific proposal} by aligning earlier semantic guidance with the current execution state. We quantify both the benefits and costs of intervention through rescues and harmful interventions in paired episodes.

\providecommand{\sys}{S\textsuperscript{2}Ctrl}
\section{Method}
\label{sec:method}

\begin{figure*}[t]
    \centering
    \includegraphics[width=\textwidth]{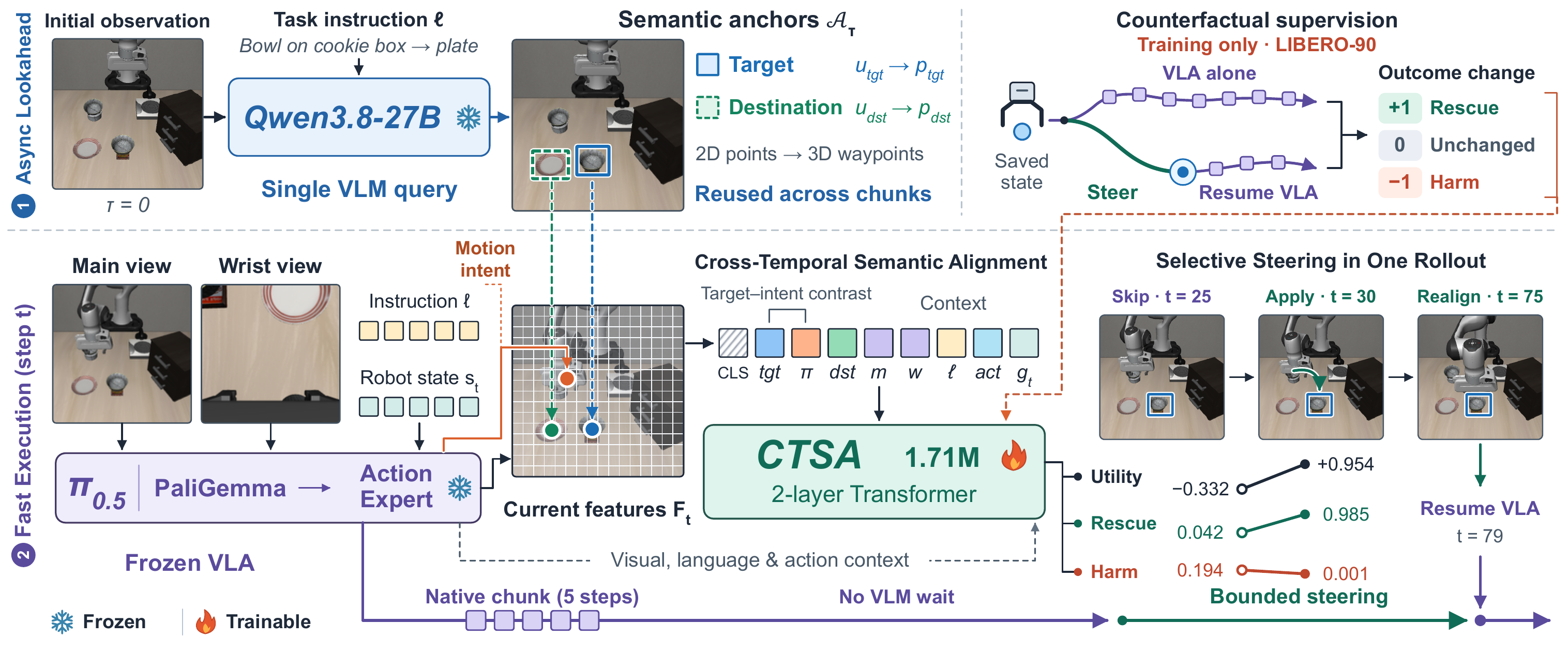}
    \caption{\textbf{From one VLM query to repeated steering decisions.} \textbf{Top:} A frozen VLM locates the target and destination in the initial image. \textbf{Bottom:} CTSA samples current VLA features at these anchors and along the proposed motion to assess candidate interventions. The controller selectively executes bounded steering and returns control to the VLA. The auxiliary 3D offset refinement head $\Delta\hat{p}$ is omitted for clarity.}
    \label{fig:arch}
\end{figure*}

A robot can locate a cup in the first frame. It may take several more actions to tell whether the gripper needs to change course. \sys{} separates these two decisions in time (Figure~\ref{fig:arch}). As the VLA begins to act, an independently pretrained VLM grounds the task in a single query. Our Cross-Temporal Semantic Alignment (CTSA) module revisits that grounding using the VLA's current features. We freeze both models and train only the 1.71M parameters of CTSA.

\subsection{Speculative Steering}
\label{sec:speculative}

At each replanning step $t$, the VLA proposes an action chunk $A_t^\pi=\pi(o_t,\ell)$ from observation $o_t$ and instruction $\ell$. We ask whether intervening now improves the chance of completing the task.

From the same state, let $Y_t^0$ denote the binary outcome of following the VLA alone and $Y_t^k$ the outcome of first applying correction $k$ and then resuming the VLA. Given the anchors, policy features, proposed motion, and robot state, collectively $x_t$, the utility of $k$ is
\begin{equation}
\begin{aligned}
U_k(x_t) &= \mathbb{E}[Y_t^k-Y_t^0\mid x_t]\\
         &= P_k^{\mathrm{rescue}}(x_t)-P_k^{\mathrm{harm}}(x_t).
\end{aligned}
\label{eq:steering_utility}
\end{equation}
A rescue turns failure into success. A harmful intervention turns success into failure. If both continuations succeed, the correction has zero utility.

\subsection{Asynchronous Semantic Grounding}
\label{sec:grounding}

For open pick-and-place tasks, the VLM receives the initial third-person image at $\tau=0$ and the instruction $\ell$. It predicts target and destination boxes, their support types, and a grasp type. We back-project each box center through the calibrated camera and intersect the ray with a plane whose height depends on the predicted support type. We retain the image coordinates $(u_{\mathrm{tgt}},u_{\mathrm{dst}})$ to query visual features and the 3D waypoints $(p_{\mathrm{tgt}},p_{\mathrm{dst}})$ to guide motion.

Let $t_{\mathrm{ready}}$ be the first step at which the anchors are available. The controller polls at five-step chunk boundaries. It executes the VLA chunk immediately for $t<t_{\mathrm{ready}}$ and can reuse the anchors at every decision thereafter. The age of an available anchor is $t-\tau$. A result that arrives too late to guide the reach can still guide placement. Live runs use the actual arrival step. Controlled runs release precomputed anchors at a prescribed step.

\subsection{Cross-Temporal Semantic Alignment}
\label{sec:ctsa}

\paragraph{Where is the policy heading?}
We project a point 10\,cm ahead of the gripper along the mean planar motion of the proposed chunk into the main view to obtain $u_\pi(t)$. Bilinear sampling on the current main-view feature grid $F_t$ of $\pi_{0.5}$~\citep{pi2025pi05} yields
\begin{equation}
\begin{aligned}
f_{\mathrm{tgt}}&=F_t(u_{\mathrm{tgt}}), \quad f_{\mathrm{dst}}=F_t(u_{\mathrm{dst}}),\\
f_\pi&=F_t(u_\pi(t)).
\end{aligned}
\label{eq:anchor_reads}
\end{equation}
The initial VLM query tells us \emph{where to look}. The VLA tells us \emph{what is there now}. Reading all three locations from $F_t$ puts the earlier grounding and the current motion intent in the same visual representation.

\paragraph{Would steering help now?}
We combine these local features with pooled main-view, wrist-view, and instruction features. A shared projection maps the six normalized features to 192 dimensions. Two more tokens encode the pooled action-expert features for the five proposed actions and a standardized 41-dimensional vector $g_t$ of relative geometry, gripper state, motion, timing, and feature similarities. We prepend a learned summary token and add role embeddings. A two-layer, four-head Transformer processes the nine tokens.

From its outputs $H$, we form a comparative representation
\begin{equation}
z_t=\mathrm{LayerNorm}\bigl([H_{\mathrm{cls}},\,H_{\mathrm{tgt}}-H_\pi,\,g_t]\bigr).
\label{eq:ctsa_readout}
\end{equation}
The difference $H_{\mathrm{tgt}}-H_\pi$ makes the contrast between the target and the policy's intent explicit. Separate heads predict utility $\hat u_k$, rescue and harm scores $\hat r_k,\hat h_k$, and bounded 3D refinements $\Delta\hat{p}\in\mathbb{R}^6$ for the two anchors. Two corrections can have the same expected utility yet differ sharply in how often they disrupt successful trajectories. The separate scores let us account for this risk at execution time.

\subsection{Selective Steering and Execution}
\label{sec:steering_execution}

At each eligible chunk boundary, we check three operations in the order below. During approach and grasp recovery, geometric cues identify candidate corrections. CTSA accepts a candidate only when
\begin{equation}
\hat u_k>\alpha_k,\quad \hat r_k>\beta_k,\quad \hat h_k<\gamma_k.
\label{eq:ctsa_gate}
\end{equation}
Rejecting a correction preserves the anchor for the next decision. If the gripper continues to diverge, CTSA can accept a correction at the very next chunk.

\paragraph{Target redirection.}
Before the first closure, we check whether the gripper is moving away from the target or descending far from it. On acceptance, we steer the open gripper above the target. We adjust the waypoint by half the target's predicted planar offset in $\Delta\hat{p}$, clipped to $\pm2$\,cm per axis.

\paragraph{Grasp recovery.}
After lift onset, a near-zero finger gap on two consecutive checks while the gripper is commanded to close suggests an empty grasp. If CTSA approves a retry, the gripper reopens and returns above the target.

\paragraph{Destination redirection.}
Once the finger gap and lift indicate a grasp, we can track progress toward the destination through end-effector motion. A large remaining distance coupled with a heading error or a stall directly triggers redirection. The controller moves the object to the destination, releases it, and retreats.

\paragraph{Returning control.}
If no operation is selected, the VLA chunk executes unchanged. Otherwise, a closed-loop Cartesian controller temporarily takes over. When the operation finishes or reaches its step limit, the VLA replans from the new observation. Appendix~\ref{app:impl} gives the triggers, thresholds, and execution budgets.

\subsection{Learning from Counterfactual Outcomes}
\label{sec:counterfactual_training}

We roll out both continuations in Eq.~\eqref{eq:steering_utility} from the same saved simulator state. The difference $\Delta y=Y_t^k-Y_t^0$ is $+1$ for a rescue, $-1$ for a harmful intervention, and $0$ for an unchanged outcome. From 396 episodes we collect 1,546 paired examples across the three operations and 505 examples of letting the VLA continue.

We train and calibrate CTSA exclusively on LIBERO-90~\citep{liu2023libero}, using 1,522 examples from 13 scenes for training and 529 from four disjoint scenes for model selection and threshold calibration, leaving all evaluation suites and LIBERO-Pro perturbations completely unseen by CTSA.

We optimize CTSA with
\begin{equation}
\begin{aligned}
\mathcal{L}={}&\mathcal{L}_{\mathrm{util}}+0.2\mathcal{L}_{\mathrm{pass}}
  +\mathcal{L}_{\mathrm{rescue}}\\
 &+1.1\mathcal{L}_{\mathrm{harm}}+\mathcal{L}_{\mathrm{fp}}
  +0.25\mathcal{L}_{\Delta p}.
\end{aligned}
\label{eq:ctsa_training}
\end{equation}
We regress $\hat u_k$ to $\Delta y$ with smooth L1 loss and anchor the utility of passing at zero. Weighted binary cross-entropy supervises rescue and harm separately. On successful unassisted trajectories, $\mathcal{L}_{\mathrm{fp}}$ penalizes positive intervention utilities and rescue predictions. A masked smooth L1 loss supervises $\Delta\hat{p}$ wherever ground-truth anchor positions are available.

\providecommand{\sys}{S\textsuperscript{2}Ctrl}
\section{Experiments}
\label{sec:experiments}

Can a VLM improve manipulation while the VLA keeps acting? We evaluate the gains from speculative steering, the cost of intervening without selectivity, and the impact of asynchronous latency. We then swap each frozen foundation model in turn to test zero-retraining transfer.

\begin{table*}[t]
\centering
\caption{\textbf{Success rates (\%) on LIBERO and LIBERO-Pro.} \textbf{(a--b)} Our 8,000 LIBERO-Pro pairs grouped by perturbation and task suite, respectively. External results are reported under their original protocols~\citep{wang2026evaplanning,chen2026peargo}. \textbf{(c)} Aggregate results including 2,000 standard LIBERO pairs. $\Delta$ denotes gains over paired Direct in percentage points (pp). \textbf{Bold} marks significant \sys{} gains ($p<0.01$).}
\label{tab:s2main}
\small
\setlength{\tabcolsep}{3.5pt}
\renewcommand{\arraystretch}{1.08}
\begin{minipage}[t]{.49\textwidth}
\centering
\textbf{(a) By perturbation}\par\smallskip
\resizebox{\linewidth}{!}{%
\begin{tabular}{@{}lrrrrr@{}}
\toprule
Policy & Pos. & Task & Obj. & Lang. & Mean\\
\midrule
OpenVLA~\citep{kim2025openvla} & 0.00 & 0.00 & 93.00 & 97.25 & 47.56\\
$\pi_{0.5}$~\citep{pi2025pi05} & 20.75 & 0.75 & 96.00 & 95.75 & 53.31\\
OpenWAM-$\alpha$~\citep{wang2026openwam} & 26.10 & 25.25 & 84.45 & 95.95 & 57.94\\
\midrule
Direct (RLinf)~\citep{yu2025rlinf} & 42.85 & 47.15 & 73.85 & 86.15 & 62.50\\
\textbf{\sys{} (Ours)} & \textbf{50.65} & \textbf{53.65} & 72.60 & 86.35 & \textbf{65.81}\\
$\Delta$ (pp) & $\mathbf{+7.80}$ & $\mathbf{+6.50}$ & $-1.25$ & $+0.20$ & $\mathbf{+3.31}$\\
\bottomrule
\end{tabular}}
\end{minipage}\hfill
\begin{minipage}[t]{.49\textwidth}
\centering
\textbf{(b) By task suite}\par\smallskip
\resizebox{\linewidth}{!}{%
\begin{tabular}{@{}lrrrrr@{}}
\toprule
Policy & Spatial & Object & Goal & Long & Mean\\
\midrule
Qwen3.8-27B & 0.4 & 2.1 & 3.4 & 0.3 & 1.6\\
PEAR~\citep{tang2026pear} & 77.5 & 82.7 & 46.9 & 40.1 & 61.8\\
PEAR-Go~\citep{chen2026peargo} & 72.7 & 83.0 & 57.3 & 40.2 & 63.3\\
\midrule
Direct (RLinf)~\citep{yu2025rlinf} & 70.00 & 78.10 & 56.20 & 45.70 & 62.50\\
\textbf{\sys{} (Ours)} & \textbf{76.35} & 76.90 & \textbf{63.95} & 46.05 & \textbf{65.81}\\
$\Delta$ (pp) & $\mathbf{+6.35}$ & $-1.20$ & $\mathbf{+7.75}$ & $+0.35$ & $\mathbf{+3.31}$\\
\bottomrule
\end{tabular}}
\end{minipage}
\par\smallskip
\textbf{(c) Paired results across evaluation settings}\par\smallskip
\begin{tabular*}{\textwidth}{@{\extracolsep{\fill}}lrrrrrr@{}}
\toprule
Setting & Pairs & Direct & \sys{} & $\Delta$ (pp) & Net gain (episodes) & McNemar $p$\\
\midrule
Position + Task & 4,000 & 45.00 & \textbf{52.15} & $\mathbf{+7.15}$ & $+286$ & $5.14\times10^{-43}$\\
Four perturbations & 8,000 & 62.50 & \textbf{65.81} & $\mathbf{+3.31}$ & $+265$ & $1.94\times10^{-24}$\\
Standard & 2,000 & 88.55 & 88.30 & $-0.25$ & $-5$ & $0.597$\\
All five settings & 10,000 & 67.71 & \textbf{70.31} & $\mathbf{+2.60}$ & $+260$ & $8.42\times10^{-22}$\\
\bottomrule
\end{tabular*}
\end{table*}

\subsection{Experimental Setup}
\label{sec:s2setup}

\paragraph{Paired evaluation.}
We evaluate 40 tasks across LIBERO-Spatial, Object, Goal, and Long~\citep{liu2023libero}, using 50 initial states per task under standard LIBERO and four LIBERO-Pro perturbations~\citep{zhou2025liberopro}: Position (object relocation), Task (goal change), Object (appearance or identity shift), and Language (instruction paraphrase). This yields 10,000 paired episodes. Every task is counted in all averages, including non-pick-and-place tasks that run entirely under the original policy. The respective suite step caps are 220, 280, 300, and 520.

\paragraph{Controllers and timing.}
Direct runs the frozen, officially released RLinf $\pi_{0.5}$ checkpoint \href{https://huggingface.co/RLinf/RLinf-Pi05-LIBERO-130-fullshot-SFT}{\texttt{RLinf/RLinf-Pi05-LIBERO-130-fullshot-SFT}}~\citep{pi2025pi05,yu2025rlinf}; \sys{} adds frozen Qwen3.8-27B and CTSA. For broader context, the external published results in Table~\ref{tab:s2main}a and Table~\ref{tab:s2main}b are taken from the original evaluation protocols of EVA~\citep{wang2026evaplanning} and PEAR-Go~\citep{chen2026peargo}, respectively. Every pair shares the exact initial simulator state and deterministic flow-matching noise at corresponding policy steps. Unless noted, precomputed first-frame anchors are released at step 15 (0.75\,s at 20\,Hz) to isolate decision quality under controlled latency; Section~\ref{sec:s2runtime} separately sweeps delivery latency and evaluates live concurrent vLLM inference on NVIDIA A800 GPUs.

\paragraph{Metrics.}
We report success rates and differences in percentage points (pp) computed from unrounded counts. We assess statistical significance using two-sided exact McNemar tests, conservatively including all discordant pairs across the full cohort. To attribute the effect of steering directly, we also report rescues ($R$, Direct fails and the variant succeeds) and harms ($H$, the reverse) restricted to episodes in which the variant intervenes; the small residual difference between $R-H$ and total net episode gain reflects simulator and floating-point nondeterminism on un-intervened episodes.

\subsection{Main Results}
\label{sec:s2results}

\paragraph{Consistent gains under spatial and task shifts.}
Across the 8,000 LIBERO-Pro pairs, \sys{} lifts success from 62.50\% to \textbf{65.81\%} ($+3.31$\,pp, $p=1.94\times10^{-24}$), yielding 265 net additional successes (Table~\ref{tab:s2main}). On Position and Task perturbations, where external semantic grounding is most informative, success rises from 45.00\% to \textbf{52.15\%} ($+7.15$\,pp, $p=5.14\times10^{-43}$). Grouping these 4,000 pairs by reset index produces 50 matched cohorts of 80 episodes each: \sys{} outperforms Direct in \emph{all 50 cohorts} (50 wins, 0 ties, 0 losses). By suite, the largest overall gain appears on Goal ($+7.75$\,pp), where Position success jumps from 38.8\% to 56.2\% ($+17.4$\,pp), followed by Spatial ($+6.35$\,pp).

\paragraph{Preserving native skills with sparse intervention.}
On standard LIBERO, \sys{} intervenes in only 14 of 2,000 episodes (0.70\%) and matches Direct closely (88.30\% vs.\ 88.55\%, $p=0.597$). Language shifts remain stable ($+0.20$\,pp). Object perturbations drop by 1.25\,pp, concentrated on the Object suite ($-9.2$\,pp), whose mechanism we diagnose in Section~\ref{sec:s2anatomy}. Across all 10,000 pairs, \sys{} raises overall success from 67.71\% to \textbf{70.31\%} while intervening in just \textbf{6.96\%} of episodes.

\paragraph{Context across control paradigms.}
Our Direct baseline uses the RLinf-finetuned $\pi_{0.5}$ checkpoint under the LIBERO-Pro suite protocol, which differs in weights and evaluation setup from earlier published baselines; we therefore measure all gains strictly against paired Direct. Placed in broader context, \sys{} averages 65.81\% across LIBERO-Pro suites with both foundation models frozen and only 1.71M learned parameters, compared with 61.8\% for PEAR and 63.3\% for PEAR-Go, which train reasoning policies via reinforcement learning. \sys{} leads substantially on Goal (63.95\% vs.\ 57.3\% for PEAR-Go) and Long (46.05\% vs.\ 40.2\%), while PEAR-Go leads on the Object suite (83.0\% vs.\ 76.90\%). Appendix~\ref{app:s2details} provides full per-suite paired counts and contextual comparisons with VLS, Harness VLA, and SpecRUA.

\begin{table*}[t]
\centering
\caption{\textbf{Steering ablations on 2,000 pairs (reset indices 0--9).} Pro and All report mean success (\%) across the four perturbations and all five settings, respectively. Int.\ is the intervention rate; R/H counts rescues and harms relative to Direct among intervened episodes. Tuned heuristic and \sys{} w/o grasp recovery share the same intervention scope (target and destination redirection, no grasp recovery); Geometry-only gate trains a 34-D MLP on the same LIBERO-90 counterfactuals using only geometric, kinematic, and timing features (zero visual/semantic features); Destination-only retains transport steering without CTSA.}
\label{tab:s2ablation}
\small
\setlength{\tabcolsep}{3.5pt}
\renewcommand{\arraystretch}{1.02}
\resizebox{\textwidth}{!}{%
\begin{tabular}{@{}lrrrrrrrrrr@{}}
\toprule
Variant & Pos. & Task & Obj. & Lang. & Pro & Std. & All & Int. (\%) & R/H & $R-H$\\
\midrule
Direct & 41.00 & 47.25 & 73.25 & 87.00 & 62.13 & 89.25 & 67.55 & 0.00 & --- & ---\\
\midrule
\multicolumn{11}{@{}l}{\textit{Selectivity: geometric vs.\ learned gating}}\\
\sys{} w/o CTSA & 43.00 & 59.25 & 61.75 & 75.25 & 59.81 & 80.00 & 63.85 & 21.90 & 111/197 & $-86$\\
Tuned heuristic (no CTSA) & 46.25 & 55.75 & 67.00 & 79.00 & 62.00 & 81.25 & 65.85 & 15.25 & 87/124 & $-37$\\
\sys{} w/o grasp recovery & 49.50 & 55.50 & 72.00 & 86.00 & 65.75 & 90.25 & 70.65 & 7.50 & 71/23 & $+48$\\
Geometry-only gate (34D MLP) & 50.00 & 49.00 & 73.00 & 83.00 & 63.75 & 87.00 & 68.40 & 8.10 & 54/46 & $+8$\\
\textbf{\sys{} (Full)} & 49.25 & 56.00 & 73.50 & 86.00 & \textbf{66.19} & 89.75 & \textbf{70.90} & 7.85 & \textbf{75/19} & $+56$\\
\midrule
\multicolumn{11}{@{}l}{\textit{Steering scope and component ablations}}\\
Destination-only (no CTSA) & 50.50 & 48.50 & 75.25 & 86.75 & 65.25 & 90.25 & 70.25 & 5.10 & 50/9 & $+41$\\
w/o target redirection & 49.25 & 50.75 & 75.25 & 87.25 & 65.63 & 89.50 & 70.40 & 4.90 & 54/5 & $+49$\\
w/o destination redirection & 42.25 & 52.25 & 71.00 & 85.50 & 62.75 & 88.50 & 67.90 & 2.55 & 23/14 & $+9$\\
\midrule
\multicolumn{11}{@{}l}{\textit{Grounding analysis}}\\
\sys{} with oracle 3D anchors & 52.00 & 50.75 & 74.25 & 86.25 & 65.81 & 90.00 & 70.65 & 6.80 & 67/5 & $\mathbf{+62}$\\
\bottomrule
\end{tabular}}
\vspace{-5pt}
\end{table*}

\subsection{Why Does Selectivity Matter?}
\label{sec:s2selectivity}

\begin{figure*}[t]
    \centering
    \includegraphics[width=\textwidth]{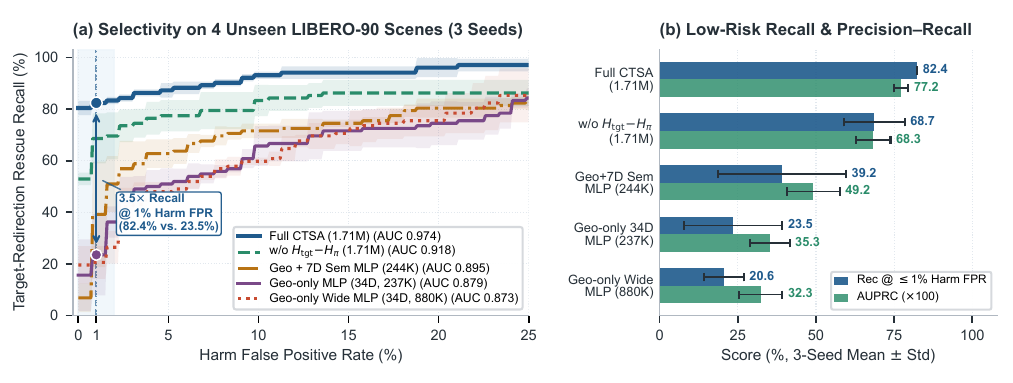}
    \caption{\textbf{Intervention selectivity across five gate architectures on four held-out LIBERO-90 scenes (3 seeds, mean $\pm$ std).} \textbf{(a)} Target-redirection rescue recall versus harm false positive rate (FPR) in the low-risk operating regime (0--25\%); at $\le 1\%$ harm FPR, full CTSA achieves $3.5\times$ the recall of a 34-D geometry-only MLP (82.4\% vs.\ 23.5\%). \textbf{(b)} Rescue recall at $\le 1\%$ harm FPR and AUPRC across architectures. CTSA achieves the strongest selectivity, with the comparative readout $H_{\mathrm{tgt}}-H_\pi$ further improving low-risk recall from 68.7\% to 82.4\%.}
    \label{fig:selectivity}
    \vspace{-8pt}
\end{figure*}

\paragraph{The cost of indiscriminate steering.}
\emph{The controller with the most rescues has the lowest success rate.} On the 2,000-episode ablation subset (reset indices 0--9), removing CTSA bypasses the learned approach and recovery gates along with the target refinement while holding all geometric triggers, destination redirection, and step budgets fixed. This ungated variant rescues 111 episodes but incurs 197 harms, reducing overall success to 63.85\%, well below Direct's 67.55\% (Table~\ref{tab:s2ablation}). Restoring CTSA trades 36 rescues (111 to 75) to eliminate 178 harms (197 to 19), cutting harmful interventions by \textbf{90.4\%}; the number of intervened episodes drops from 438 to 157, and the harm rate among intervened episodes falls from 45.0\% to 12.1\%. Overall success climbs to \textbf{70.90\%} ($+7.05$\,pp over the ungated controller and $+3.35$\,pp over Direct, $p=1.32\times10^{-7}$). Most of this gain comes from preserving existing skills: of the 141 additional successes restored by CTSA, 129 (91.5\%) occur on Object, Language, and Standard, where Direct already succeeds in 998 of 1,200 episodes---removing CTSA drops this count to 868, whereas restoring it brings the count back to 997.

\paragraph{Can stricter geometric rules replace CTSA?}
A natural alternative is to tighten the geometric triggers without learning when to intervene. We build a conservative geometric controller (\textit{Tuned heuristic}, Appendix~\ref{app:impl}) that disables grasp recovery, retains destination redirection, and raises angular, distance, and persistence thresholds for target redirection. It reaches 55.75\% Task success but still incurs 124 harmful interventions, lowering Standard success to 81.25\% and overall success to 65.85\% (Table~\ref{tab:s2ablation}; full paired tests in Appendix~\ref{app:s2details}). Under the same intervention scope, \sys{} w/o grasp recovery achieves nearly identical Task success (55.50\% vs.\ 55.75\%) while cutting harmful interventions from 124 to 23, raising Standard success by 9.00\,pp (81.25\% to 90.25\%), and delivering 96 net additional successes overall ($+4.80$\,pp, $p=1.40\times10^{-10}$), with 84 (87.5\%) concentrated in Object, Language, and Standard. Restoring grasp recovery in full \sys{} further reaches 56.00\% Task success with 75.1\% fewer target redirections than Tuned heuristic (50 vs.\ 201), cuts harms from 124 to 19 (zero on Standard), and raises overall success by 5.05\,pp ($p=2.83\times10^{-12}$). At comparable Task success, learned selectivity substantially reduces the cost of intervention.

\paragraph{Semantic alignment improves intervention selectivity.}
We train a \textit{Geometry-only gate} on the same LIBERO-90 counterfactuals using only 34 geometric, kinematic, and timing features (Appendix~\ref{app:impl}). Learning from counterfactual outcomes improves overall success over Tuned heuristic by 2.55\,pp ($p=8.20\times10^{-4}$). At nearly identical intervention rates (7.85\% vs.\ 8.10\%), \sys{} increases rescues from 54 to 75 and reduces harms from 46 to 19, yielding seven times as many net rescues (56 vs.\ 8). The difference is most striking before grasping. Despite invoking target redirection less often (50 vs.\ 57 episodes), CTSA turns a net loss of 32 episodes (4 rescues, 36 harms) into a net gain of 12 (25 rescues, 13 harms). Relative to the geometry-only gate, \sys{} improves overall success by 2.50\,pp ($p=5.45\times10^{-5}$), Task success by 7.00\,pp ($p=6.17\times10^{-5}$), and Standard success by 2.75\,pp ($p=0.019$). Three-seed ablations on held-out LIBERO-90 scenes reveal that the advantage of semantic alignment grows as the tolerance for harmful interventions decreases (Figure~\ref{fig:selectivity}). At $\le 1\%$ harm FPR, CTSA achieves $3.5\times$ the rescue recall of the geometry-only gate (82.4\% vs.\ 23.5\%).

\paragraph{What is lost by restricting intervention scope?}
A complementary strategy is to avoid pre-grasp intervention altogether. \textit{Destination-only} steering without CTSA achieves 70.25\% overall success and strong Position gains (50.50\% vs.\ 41.00\% for Direct), with only 9 harms. However, its Task success remains close to Direct (48.50\% vs.\ 47.25\%), because transport corrections cannot resolve an incorrect object selection. Relative to destination-only steering, \sys{} raises Task success by 7.50\,pp ($p=2.83\times10^{-6}$) and combined Position and Task success by 3.13\,pp ($p=2.23\times10^{-3}$). Full paired comparisons across all five settings are reported in Appendix~\ref{app:s2details}. Geometric guidance can correct where a robot carries an object; selective steering lets it reconsider which object to pick while largely preserving the underlying policy's skills.

\subsection{Anatomy of Speculative Steering}
\label{sec:s2anatomy}

\begin{figure*}[t]
    \centering
    \includegraphics[width=\textwidth]{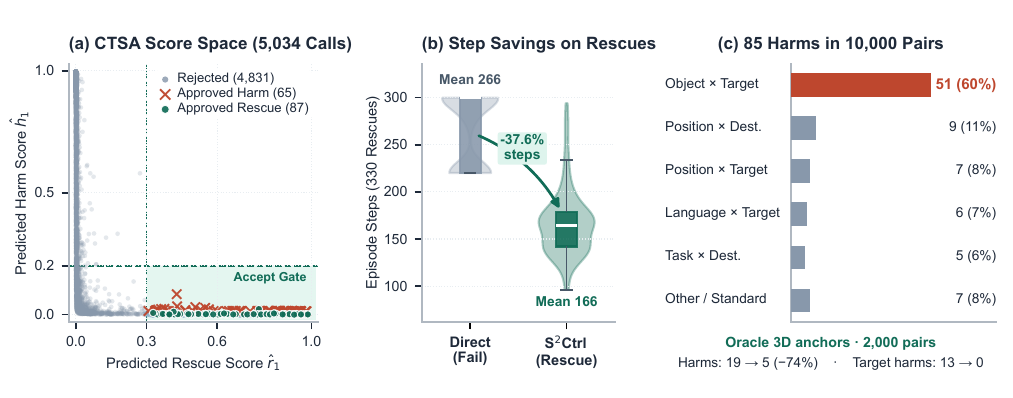}
    \caption{\textbf{Steering decisions and outcomes across 10,000 pairs.} \textbf{(a)} Rescue and harm scores for 5,034 target-redirection calls (51 outcome-neutral accepted calls omitted); the shaded region shows the rescue and harm thresholds. \textbf{(b)} Episode lengths for 330 rescues and their paired Direct failures. \textbf{(c)} Breakdown of 85 harms by perturbation and operation (oracle comparison uses 2,000 pairs).}
    \label{fig:xray}
    \vspace{-12pt}
\end{figure*}

\paragraph{Complementary steering across manipulation stages.}
Each steering operation addresses a distinct failure mode (Table~\ref{tab:s2ablation}). Removing destination redirection costs 7.00\,pp on Position and 3.00\,pp overall, showing that a policy can grasp the right object yet still carry it to a stale location. Removing target redirection leaves Position intact but costs 5.25\,pp on Task, where selecting the right object before contact is decisive; across the full 10,000 pairs, target redirection on Task achieves 85 rescues with \emph{zero harms}. Across all 10,000 pairs, destination redirection contributes 242 rescues against 19 harms (12.7:1), while grasp recovery adds 0.25\,pp overall.

\paragraph{One anchor, two decisions.}
In the bowl-placement episode from Figure~\ref{fig:teaser}a (Spatial Task 05, reset 03), CTSA rejects target redirection at step 25 ($\hat u=-0.332$) while the gripper's trajectory remains ambiguous, then accepts it one chunk later at step 30 ($\hat u=+0.954$, $\hat r=0.985$, $\hat h=0.001$) using the same initial anchor as the gripper moves farther from the target. The robot completes the task in 142 steps, whereas both Direct and the ungated controller (which intervenes prematurely at step 25) exhaust the 220-step budget.

\paragraph{Grounding precision versus execution arbitration.}
Of the 85 harmful interventions across all 10,000 episodes, 51 (60.0\%) occur during target redirection under Object perturbations, where appearance swaps can mislead the RGB VLM (in one tomato-sauce color-swap case, the VLM grounds the wrong object and CTSA assigns $\hat h=0.001$; Figure~\ref{fig:xray}a,c and Appendix Figure~\ref{fig:app_filmstrips}). Substituting exact simulator 3D coordinates on the 2,000-episode subset eliminates these upstream localization errors and lowers harms from 19 to 5 (Table~\ref{tab:s2ablation}). Yet overall success with oracle geometry does not surpass \sys{} using frozen VLM anchors (70.65\% vs.\ 70.90\%, with rescues dropping from 75 to 67). Spatial precision is therefore only one factor in improving execution: how the controller interprets, arbitrates, and acts upon external guidance at decision time is equally critical.

\subsection{Non-Blocking Execution and Efficiency}
\label{sec:s2runtime}

\begin{figure*}[t]
    \centering
    \includegraphics[width=\textwidth]{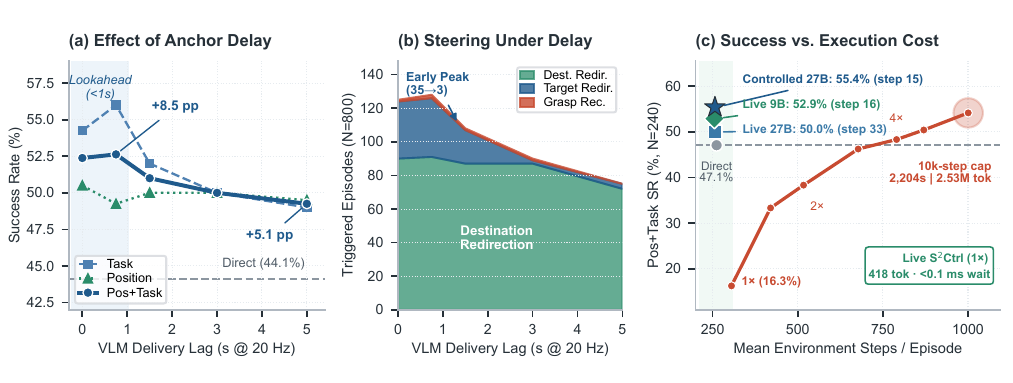}
    \caption{\textbf{Anchor delay and execution cost.} \textbf{(a--b)} Success rates and steering operations as anchor delivery is delayed by up to 5\,s on 800 Position and Task pairs. \textbf{(c)} Success rate versus mean steps per episode on 240 matched cases; red points show Harness VLA at different step limits.}
    \label{fig:systems}
    \vspace{-6pt}
\end{figure*}

\paragraph{Graceful degradation under delivery latency.}
Holding observations and anchors fixed across 800 Position and Task pairs (Direct: 44.13\%), we sweep the anchor release step across $\{0, 15, 30, 60, 100\}$ (0--5\,s at 20\,Hz; Figure~\ref{fig:systems}a--b). Success remains nearly flat from step 0 (52.38\%) to step 15 (52.63\%, $+8.50$\,pp) and degrades smoothly through step 30 (51.00\%) and step 60 (50.00\%) to step 100 (49.25\%, still \textbf{$+5.13$\,pp} above Direct, $p=1.04\times10^{-6}$). Across the entire 5\,s lag span, harmful interventions stay tightly bounded at 4--6 episodes. Mechanistically, delaying delivery from step 15 to step 60 reduces pre-grasp target redirections from 35 to 2, while destination redirections remain nearly unchanged (91 to 87): early grounding primarily benefits approach, while later arrivals can still guide transport.

\begin{table*}[t]
\centering
\caption{\textbf{Execution cost on 240 matched Position and Task episodes (reset indices 1--3).} Harness VLA and \sys{} (27B) share frozen RLinf $\pi_{0.5}$ and Qwen3.8-27B; \sys{} (Live, 9B) replaces the VLM with frozen Qwen3.5-9B without retraining CTSA. $1\times$ denotes the standard suite limits; Harness VLA rows apply different cutoffs to the same runs. Live runs use single-robot asynchronous concurrent serving (Appendix~\ref{app:impl}). Steps, elapsed time, VLM wait time, and input tokens are averaged over all 240 episodes. Bold marks the highest live success rate.}
\label{tab:s2online}
\small
\setlength{\tabcolsep}{3.2pt}
\renewcommand{\arraystretch}{1.08}
\resizebox{\textwidth}{!}{%
\begin{tabular}{@{}llrrrrrrrr@{}}
\toprule
Controller & Step cap & Solved & Pos. & Task & Mean (\%) & Steps/ep. & Time (s) & VLM wait (s) & In tok/ep.\\
\midrule
Direct & $1\times$ & 113/240 & 43.33 & 50.83 & 47.08 & 261.5 & --- & 0.0 & 0\\
Harness VLA & $1\times$ & 39/240 & 14.17 & 18.33 & 16.25 & 305.3 & --- & --- & ---\\
Harness VLA & $4\times$ & 116/240 & 43.33 & 53.33 & 48.33 & 790.2 & --- & --- & ---\\
Harness VLA & $5\times$ & 121/240 & 45.00 & 55.83 & 50.42 & 870.1 & --- & --- & ---\\
Harness VLA & 10,000 & 130/240 & 49.17 & 59.17 & 54.17 & 1,000.6 & 2,204.4 & 2,091.4 & 2,526,367\\
\midrule
\sys{} (Live, 27B) & $1\times$ & 120/240 & 49.17 & 50.83 & 50.00 & 257.0 & 16.6 & 0.0 & 418\\
\sys{} (Live, 9B) & $1\times$ & 127/240 & 48.33 & 57.50 & \textbf{52.92} & 255.3 & 15.3 & 0.0 & 418\\
\sys{} (Controlled, 27B, step 15) & $1\times$ & 133/240 & 50.83 & 60.00 & 55.42 & 256.7 & --- & 0.0 & ---\\
\bottomrule
\end{tabular}}
\vspace{-6pt}
\end{table*}

\paragraph{Live concurrent inference and budget comparison.}
We evaluate \sys{} against Harness VLA~\citep{zhang2026harnessvla} on 240 matched Position and Task episodes (156 eligible for single-shot grounding; Table~\ref{tab:s2online}, Figure~\ref{fig:systems}c, Appendix~\ref{app:s2details}). Under single-robot concurrent serving (Appendix~\ref{app:impl}), Qwen3.8-27B completes all 156 queries before episode termination with a median latency of 3.44\,s and median arrival at step 33. Keeping VLM inference off the control critical path ($<0.1$\,ms mean wait), \sys{} (Live, 27B) finishes in 16.6\,s per episode and reaches 50.00\% (120/240, $+2.92$\,pp over Direct, 12/3 intervened R/H) within the $1\times$ budget---outperforming Direct (47.08\%) and Harness VLA across $1\times$ (16.25\%) through $4\times$ (48.33\%) step caps while executing $3.1\times$ fewer steps than Harness VLA at $4\times$ (257.0 vs.\ 790.2).

Because the same frozen CTSA transfers across VLMs without retraining (Section~\ref{sec:s2transfer}), substituting the $3\times$ smaller Qwen3.5-9B cuts median live latency to 1.57\,s and shifts median arrival to step 16. By step 30, all 156 responses have arrived with 9B, compared with only 12 of 156 (7.69\%) with 27B. With earlier anchor delivery, target redirections increase from 2 to 11. Live 9B reproduces the aggregate target-redirection statistics of its controlled step-15 reference, with 7 rescues and zero harms. Overall live success rises to 52.92\% (127/240, $+5.83$\,pp over Direct, exact McNemar $p=0.0043$, 16/1 intervened R/H) in 15.3\,s per episode ($<0.1$\,ms mean wait)---exceeding Harness VLA at $5\times$ (50.42\%) with $3.4\times$ fewer steps (255.3 vs.\ 870.1) and matching its own controlled step-15 reference (52.08\%).

In contrast, reaching 54.17\% under Harness VLA's 10,000-step cap ($19\times$--$45\times$ suite limits) requires 2,204.4\,s per episode, of which 2,091.4\,s (94.9\%) is spent waiting across 48.8 VLM turns and 2.53M input tokens. Live \sys{} keeps VLM inference off the control critical path while cutting VLM turns by $75\times$ (0.65 vs.\ 48.8), input tokens by $>6{,}000\times$ (418 vs.\ 2,526,367), and output tokens by $155\times$--$178\times$ (84.8/73.8 vs.\ 13,126). With controlled step-15 delivery, \sys{} (27B) reaches 55.42\% (133/240, $p=3.25\times10^{-4}$, 21/1 intervened R/H), surpassing Harness VLA's 10,000-step cap within the $1\times$ action budget. Under non-blocking execution, timely pre-grasp delivery can outweigh raw VLM scale. Appendix~\ref{app:s2details} and Appendix~\ref{app:impl} further report full per-suite breakdowns and a shared-server contention stress test (11.12\,s median latency, arrival at step 96) that maintains non-blocking execution and 49.17\% success.

\paragraph{Negligible fast-loop overhead.}
Across all 10,000 episodes, CTSA adds a median forward latency of only \textbf{3.09\,ms} per invocation, amortizing to \textbf{0.12\,ms per step}. Steering also reduces total executed simulator steps by 0.96\% overall and shortens rescued episodes by \textbf{37.6\%} (from 266.2 to 166.0 steps on average; Figure~\ref{fig:xray}b).

\begin{table*}[t]
\centering
\caption{\textbf{Transfer with frozen CTSA on the 2,000 pairs from Table~\ref{tab:s2ablation}.} CTSA weights, normalization, and thresholds remain fixed. Arrows show success rates (\%) from Direct (D) to \sys{} (S); $\Delta$ is the gain in pp for each backbone, P+T averages Position and Task, and $p$-values test the four-perturbation mean (1,600 pairs).}
\label{tab:s2transfer}
\small
\setlength{\tabcolsep}{3.5pt}
\renewcommand{\arraystretch}{1.08}
\resizebox{\textwidth}{!}{%
\begin{tabular}{@{}llrrrrrrr@{}}
\toprule
$\pi_{0.5}$ & VLM & $\Delta$ P+T & Pro (Direct $\to$ \sys{}) & $\Delta$ Pro & $p$ (Pro) & Std.\ (D $\to$ S) & All (D $\to$ S) & R/H\\
\midrule
RLinf & Qwen3.8-27B & $+8.50$ & $62.13\to66.19$ & $+4.06$ & $8.09\times10^{-8}$ & $89.25\to89.75$ & $67.55\to70.90$ & 75/19\\
RLinf & Qwen3.5-9B & $+3.63$ & $62.13\to63.75$ & $\mathbf{+1.63}$ & $0.022$ & $89.25\to87.00$ & $67.55\to68.40$ & 44/37\\
LeRobot & Qwen3.8-27B & $+4.88$ & $55.94\to57.94$ & $\mathbf{+2.00}$ & $3.13\times10^{-4}$ & $97.75\to96.50$ & $64.30\to65.65$ & 45/6\\
\bottomrule
\end{tabular}}
\vspace{-6pt}
\end{table*}

\subsection{Transfer Without Retraining}
\label{sec:s2transfer}

We replace each frozen foundation model independently while keeping CTSA's 1.71M weights, feature normalization statistics, and decision thresholds untouched (Table~\ref{tab:s2transfer}). Replacing the 27B VLM with the $3\times$ smaller \texttt{Qwen3.5-9B} preserves a statistically significant \textbf{$+1.63$\,pp} gain across the four LIBERO-Pro perturbations ($p=0.022$, $+3.63$\,pp on Position and Task) and maintains a higher overall success rate (68.40\% vs.\ 67.55\%).

Switching the policy backbone to the independently trained LeRobot implementation of $\pi_{0.5}$ also transfers effectively: \sys{} raises Position and Task success by \textbf{$+4.88$\,pp} (22.50\% to 27.38\%), improves the four-perturbation mean by \textbf{$+2.00$\,pp} ($p=3.13\times10^{-4}$), and lifts five-setting success by $+1.35$\,pp ($p=3.60\times10^{-3}$) with 45 rescues against only 6 harms. On Position alone, \sys{} achieves \textbf{29 rescues and zero harms} ($+6.50$\,pp). On LeRobot Standard, \sys{} intervenes in only 1 of 400 episodes with zero rescues and zero harms (0/0); all five outcome flips occur in episodes without intervention ($p=0.063$). Because CTSA arbitrates directly over the VLA's own visual representations and relative motion geometry, the same frozen interface transfers across both VLM scales and policy implementations with zero additional data or tuning.

\FloatBarrier
\providecommand{\sys}{S\textsuperscript{2}Ctrl}
\section{Conclusion}
\label{sec:conclusion}

We introduced \sys{}, a speculative steering framework that enables independently pretrained VLMs and VLAs to collaborate without blocking robot control. By separating the generation of steering signals from the decision to apply them, \sys{} allows reasoning to proceed concurrently with execution while preserving the autonomy of the underlying policy. Across 10,000 paired episodes, \sys{} improves LIBERO-Pro success by 3.31\,pp. Ablation studies show a 90.4\% reduction in harmful interventions, and the same framework transfers across models without retraining. Live concurrent experiments further confirm that \sys{} keeps VLM inference off the control critical path ($<0.1$\,ms mean wait) under multi-second VLM latency (1.57--3.44\,s), achieving statistically significant real-time gains ($+5.83$\,pp, $p=0.0043$) with a frozen 9B VLM and zero CTSA retraining. Our findings highlight a broader principle for embodied intelligence: a robot can reason ahead of time while reserving the decision to intervene until the moment of action.

\section*{Impact Statement}
This work aims to advance robotic manipulation by improving the reliability and responsiveness of vision-language-action control. Selective intervention may help reduce unintended disruptions during autonomous execution. Deploying autonomous manipulators in physical environments requires additional safety mechanisms and domain-specific validation, particularly when robots operate alongside humans.

\bibliographystyle{ieeenat_fullname}
\setlength{\bibsep}{2.5pt plus 0.4pt}
\bibliography{main}

\appendix
\clearpage
\numberwithin{figure}{section}
\numberwithin{table}{section}
\section{Extended Experimental Analysis}
\label{app:s2details}

We provide additional analyses across task suites and initial states, the trade-off between rescues and harms, and representative steering decisions.

\begin{figure*}[htbp]
    \centering
    \includegraphics[width=\textwidth]{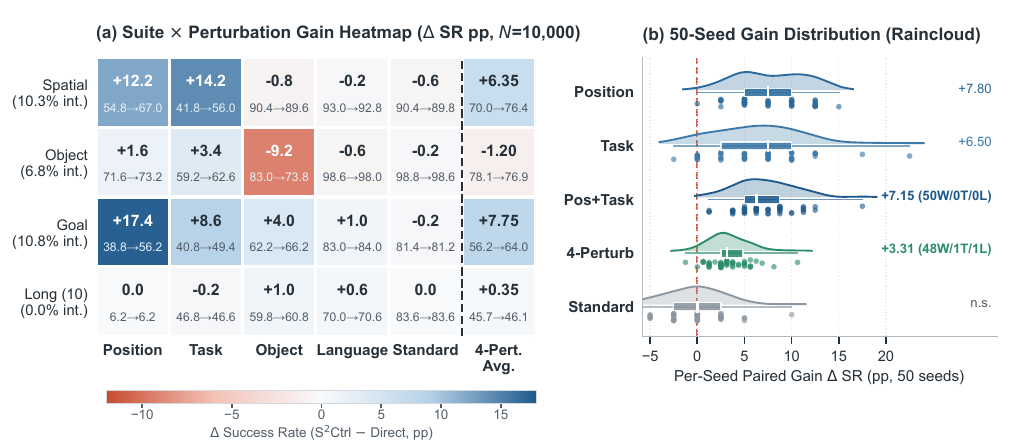}
    \caption{\textbf{Paired success gains over Direct (pp).} \textbf{(a)} Gains by suite and setting, with intervention rates by suite. \textbf{(b)} Distribution of gains across 50 cohorts grouped by reset index.}
    \label{fig:app_heatmap}
\end{figure*}

\begin{figure*}[htbp]
    \centering
    \includegraphics[width=\textwidth]{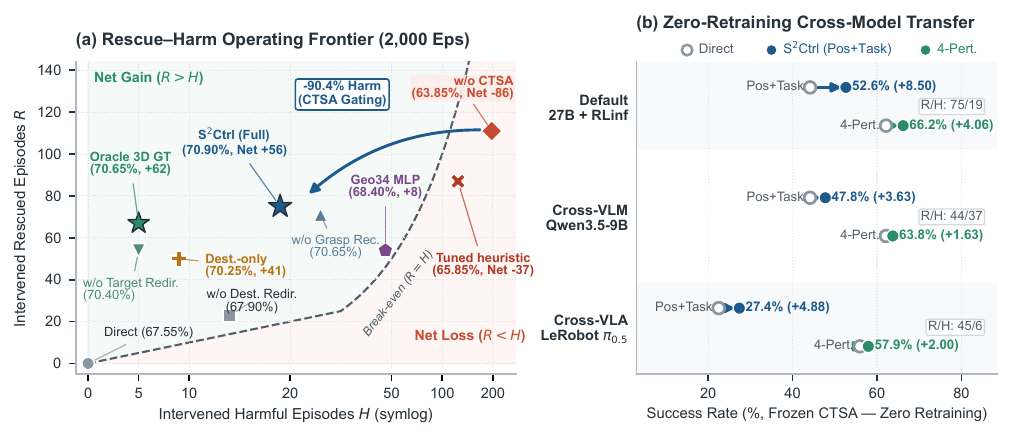}
    \caption{\textbf{Steering trade-offs and transfer on 2,000 pairs.} \textbf{(a)} Rescues versus harms among intervened episodes across CTSA-gated ablations, the 34-D geometry-only learned gate (strictly Pareto-dominated by full \sys{}), and no-CTSA geometric baselines; points above $R=H$ indicate net gain. \textbf{(b)} Paired success rates after changing the VLM or $\pi_{0.5}$ implementation with CTSA fixed.}
    \label{fig:app_frontier}
\end{figure*}

\begin{figure*}[!htbp]
    \centering
    \includegraphics[width=0.92\textwidth]{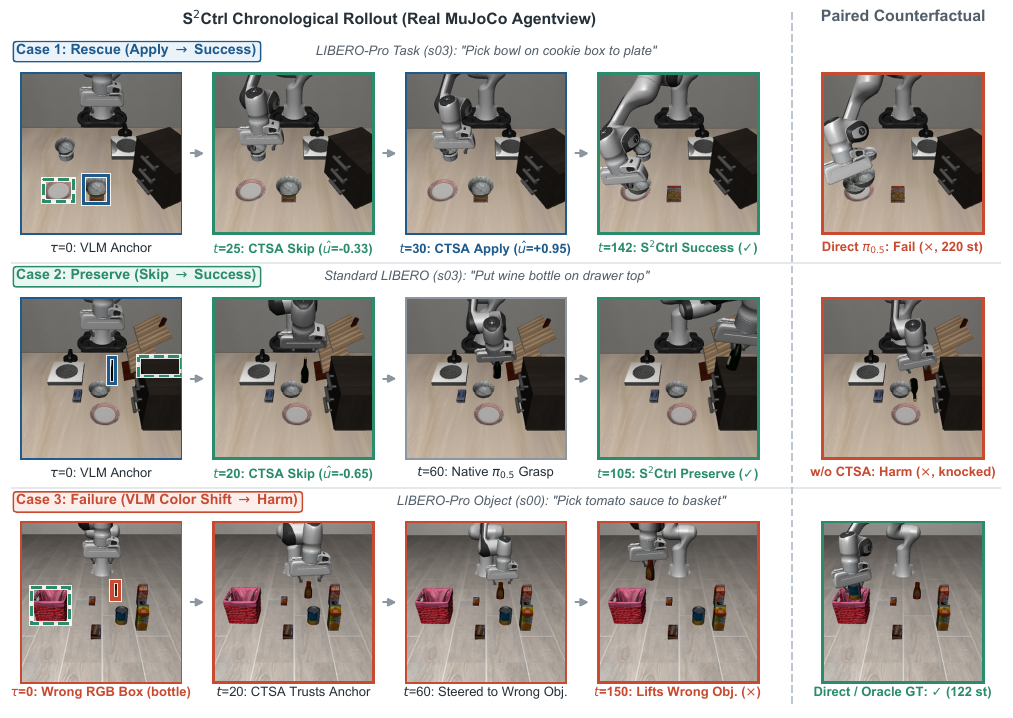}
    \caption{\textbf{Three steering decisions.} From top to bottom, CTSA redirects the gripper to the target bowl, skips an unnecessary correction, and accepts an incorrect target. The last column shows a paired rollout from the same initial state.}
    \label{fig:app_filmstrips}
\end{figure*}

\begin{table*}[!htbp]
\centering
\caption{\textbf{Full paired outcome counts across 10,000 episodes and per-suite breakdown on the 240-episode online cohort.} All Flips counts all discordant pairs (Direct Fail / Variant Success vs.\ reverse) used for two-sided exact McNemar $p$-values; Int.\ R/H restricts flips to episodes with steering. Bold marks the highest live success rate in Panel~(b). Shared 27B denotes the high-latency shared-server stress test (Appendix~\ref{app:impl}). Live 9B shows no significant difference from Controlled 9B ($12/10$, $p=0.832$) or Controlled 27B ($11/17$, $p=0.345$).}
\label{tab:app_full10k}
\footnotesize
\setlength{\tabcolsep}{3.2pt}
\renewcommand{\arraystretch}{0.96}
\resizebox{\textwidth}{!}{%
\begin{tabular}{@{}lrrrrrrr@{}}
\toprule
\multicolumn{8}{@{}l}{\textbf{(a) Full 10,000-episode paired evaluation (RLinf $\pi_{0.5}$ + Qwen3.8-27B)}}\\
\midrule
Setting & Pairs & Direct (\%) & \sys{} (\%) & All Flips (Net) & Int.\ (\%) & Int.\ R/H (Net) & McNemar $p$\\
\midrule
Standard & 2,000 & 88.55 & 88.30 & 26 / 31 ($-5$) & 0.70 & 1 / 2 ($-1$) & $0.597$\\
Position & 2,000 & 42.85 & \textbf{50.65} & 202 / 46 ($+156$) & 15.65 & 166 / 17 ($+149$) & $1.68\times10^{-24}$\\
Task & 2,000 & 47.15 & \textbf{53.65} & 172 / 42 ($+130$) & 12.45 & 144 / 6 ($+138$) & $7.20\times10^{-20}$\\
\textit{Position + Task} & 4,000 & 45.00 & \textbf{52.15} & 374 / 88 ($+286$) & 14.05 & 310 / 23 ($+287$) & $5.14\times10^{-43}$\\
Object & 2,000 & 73.85 & 72.60 & 62 / 87 ($-25$) & 5.15 & 19 / 53 ($-34$) & $0.0489$\\
Language & 2,000 & 86.15 & 86.35 & 40 / 36 ($+4$) & 0.85 & 0 / 7 ($-7$) & $0.731$\\
\textbf{Four perturbations} & 8,000 & 62.50 & \textbf{65.81} & 476 / 211 ($+265$) & 8.53 & 329 / 83 ($+246$) & $1.94\times10^{-24}$\\
\textbf{All five settings} & 10,000 & 67.71 & \textbf{70.31} & 502 / 242 ($+260$) & 6.96 & 330 / 85 ($+245$) & $8.42\times10^{-22}$\\
\bottomrule
\end{tabular}}

\smallskip
\resizebox{\textwidth}{!}{%
\begin{tabular}{@{}llrrrrrrrr@{}}
\toprule
\multicolumn{10}{@{}l}{\textbf{(b) Per-suite breakdown on the 240-episode Position+Task cohort (60 episodes/suite; reset indices 1--3)}}\\
\midrule
Controller & Step cap & Spatial & Object & Goal & Long & Overall (\%) & All Flips & Int.\ R/H & McNemar $p$\\
\midrule
Direct & $1\times$ & 45.00 & 68.33 & 46.67 & 28.33 & 47.08 & --- & --- & ---\\
Harness VLA & $1\times$ & 8.33 & 20.00 & 28.33 & 8.33 & 16.25 & 13/87 & --- & $1.31\times10^{-14}$\\
Harness VLA & 10,000 & 70.00 & 61.67 & 55.00 & 30.00 & 54.17 & 56/39 & --- & $0.100$\\
\midrule
\sys{} (Shared 27B, 11.12\,s) & $1\times$ & 41.67 & 68.33 & 56.67 & 30.00 & 49.17 & 11/6 & 7/2 & $0.332$\\
\sys{} (Live 27B, 3.44\,s) & $1\times$ & 46.67 & 68.33 & 56.67 & 28.33 & 50.00 & 14/7 & 12/3 & $0.189$\\
\sys{} (Live 9B, 1.57\,s) & $1\times$ & 60.00 & 66.67 & 56.67 & 28.33 & \textbf{52.92} & 18/4 & 16/1 & $0.0043$\\
\sys{} (Controlled 9B, step 15) & $1\times$ & 58.33 & 65.00 & 56.67 & 28.33 & 52.08 & 18/6 & 13/3 & $0.0227$\\
\sys{} (Controlled 27B, step 15) & $1\times$ & 61.67 & 70.00 & 61.67 & 28.33 & 55.42 & 25/5 & 21/1 & $3.25\times10^{-4}$\\
\bottomrule
\end{tabular}}
\end{table*}

\FloatBarrier
\begin{table*}[!htbp]
\centering
\caption{\textbf{Contextual comparison with related steering and agentic control paradigms on LIBERO-Pro Position and Task perturbations.} Published figures follow each paper's original backbone, planner, memory, and step-budget protocol and are therefore not directly matched to our paired $1\times$-budget evaluation. For Harness VLA (CC), Pos.\ and Task report the unweighted 4-suite means of Table~3's position-swap (S) and instruction-redirection (T) cells (82.4\% overall; 72.1\% with Codex). SpecRUA reports combined Swap+Task success rate only (Table~1, 240 episodes).}
\label{tab:app_context}
\small
\setlength{\tabcolsep}{3.5pt}
\renewcommand{\arraystretch}{1.06}
\resizebox{\textwidth}{!}{%
\begin{tabular}{@{}llllrrr@{}}
\toprule
Method & Paradigm & Backbone / Protocol & Non-Blocking & Pos.\ (\%) & Task (\%) & P+T (\%)\\
\midrule
VLS~\citep{liu2026vls} & Denoising guidance & LeRobot $\pi_{0.5}$ (base: 23.69) & No (test-time opt.) & 35.13 & 38.50 & 36.81\\
Harness VLA (CC)~\citep{zhang2026harnessvla} & Memory agent + primitives & RLinf $\pi_{0.5}$ + CC + seed-0 mem. & No (multi-turn wait) & 79.75 & 85.00 & 82.40\\
SpecRUA~\citep{qian2026specrua} & Speculative tool RUA & Target LLM + 35B drafter (no VLA) & Partial (LLM commits) & --- & --- & 87.50\\
\midrule
\textbf{\sys{} (ours)} & Speculative steering + CTSA & Frozen RLinf $\pi_{0.5}$ + Qwen3.8-27B ($1\times$, 4,000 pairs, step 15) & \textbf{Yes (0.0\,s wait)} & \textbf{50.65} & \textbf{53.65} & \textbf{52.15}\\
\bottomrule
\end{tabular}}
\end{table*}

Table~\ref{tab:app_context} situates \sys{} alongside representative inference-time steering and agentic control methods under their respective published protocols. VLS~\citep{liu2026vls} steers frozen LeRobot $\pi_{0.5}$ via VLM-synthesized differentiable rewards and test-time denoising optimization ($+13.12$\,pp over its 23.69\% base), whereas Harness VLA~\citep{zhang2026harnessvla} relies on a closed-source coding agent (Claude Code), seed-0 task-specific memory, predominantly analytic primitives, and expanded execution budgets, and SpecRUA~\citep{qian2026specrua} operates as a pure tool-calling RUA whose target LLM verifies every physical action. In contrast, \sys{} uses open-weight frozen backbones with zero task-specific memory and strict $1\times$ action budgets while keeping VLM inference strictly off the control loop (0.0\,s wait); under matched open-weight backbones and $1\times$ budgets, our direct comparison in Table~\ref{tab:s2online} quantifies the resulting latency--success trade-off against Harness VLA.

\begin{table*}[!htbp]
\centering
\caption{\textbf{Exact two-sided McNemar tests comparing CTSA-gated steering against geometric heuristics and the geometry-only learned gate on the 2,000-episode ablation subset (reset indices 0--9).} W/L denotes paired discordant episodes (left method succeeds and right fails vs.\ reverse).}
\label{tab:app_heuristics}
\small
\setlength{\tabcolsep}{4pt}
\resizebox{\textwidth}{!}{%
\begin{tabular}{@{}llrrrl@{}}
\toprule
Comparison & Subset ($N$) & W / L & Net ($\Delta$\,pp) & Exact McNemar $p$ & Primary takeaway\\
\midrule
\sys{} vs.\ Destination-only & Task (400) & 36 / 6 & $+30$ ($+7.50$) & $2.83\times10^{-6}$ & Pre-grasp target selection\\
\sys{} vs.\ Destination-only & Pos.+Task (800) & 44 / 19 & $+25$ ($+3.13$) & $2.23\times10^{-3}$ & Core perturbation gain\\
\sys{} vs.\ Destination-only & Four pert.\ (1,600) & 62 / 47 & $+15$ ($+0.94$) & $0.180$ & Task gain partly offset on Pos./Obj.\\
\sys{} vs.\ Destination-only & Standard (400) & 5 / 7 & $-2$ ($-0.50$) & $0.774$ & Comparable Standard success\\
\sys{} vs.\ Destination-only & All five (2,000) & 67 / 54 & $+13$ ($+0.65$) & $0.275$ & Net positive; gains in Task\\
\midrule
\sys{} vs.\ Tuned heuristic & All five (2,000) & 157 / 56 & $+101$ ($+5.05$) & $2.83\times10^{-12}$ & Large net gain via selectivity\\
\sys{} vs.\ Tuned heuristic & Four pert.\ (1,600) & 117 / 50 & $+67$ ($+4.19$) & $2.28\times10^{-7}$ & Significant pooled gain\\
\sys{} vs.\ Tuned heuristic & Standard (400) & 40 / 6 & $+34$ ($+8.50$) & $3.10\times10^{-7}$ & Eliminates 31 Standard harms\\
\sys{} vs.\ Tuned heuristic & Task (400) & 22 / 21 & $+1$ ($+0.25$) & $1.000$ & Similar Task SR; 75.1\% fewer target redirs.\\
w/o grasp rec.\ vs.\ Tuned heuristic & All five (2,000) & 161 / 65 & $+96$ ($+4.80$) & $1.40\times10^{-10}$ & 87.5\% of gain in Obj./Lang./Std.\\
\midrule
\sys{} vs.\ Geometry-only gate & All five (2,000) & 100 / 50 & $+50$ ($+2.50$) & $5.45\times10^{-5}$ & Similar intervention rates (7.85\% vs.\ 8.10\%)\\
\sys{} vs.\ Geometry-only gate & Four pert.\ (1,600) & 85 / 46 & $+39$ ($+2.44$) & $8.32\times10^{-4}$ & Significant pooled perturbation gain\\
\sys{} vs.\ Geometry-only gate & Task (400) & 38 / 10 & $+28$ ($+7.00$) & $6.17\times10^{-5}$ & Improved pre-grasp target selection\\
\sys{} vs.\ Geometry-only gate & Standard (400) & 15 / 4 & $+11$ ($+2.75$) & $1.92\times10^{-2}$ & Eliminates 12 Standard harms\\
w/o grasp rec.\ vs.\ Geometry-only gate & All five (2,000) & 102 / 57 & $+45$ ($+2.25$) & $4.47\times10^{-4}$ & No grasp recovery triggered by either controller\\
Geometry-only gate vs.\ Direct & All five (2,000) & 89 / 72 & $+17$ ($+0.85$) & $0.207$ & Not significant; hurts Obj.+Lang.+Std.\\
\bottomrule
\end{tabular}}
\end{table*}

\begin{table*}[!htbp]
\centering
\caption{\textbf{Three-seed architectural ablation of CTSA on the four unseen LIBERO-90 validation scenes (529 examples; mean $\pm$ std across seeds 42--44).} All variants share identical training data, loss, sampling, and threshold-selection protocol ($\mathrm{TP}-1.8\,\mathrm{FP}$). Rec@1/3/5\% denotes target-redirection rescue recall at $\le 1\%$, $3\%$, and $5\%$ harm FPR; AUROC (R/H) evaluates rescue-vs.-harm ranking.}
\label{tab:app_ctsa_ablation}
\small
\setlength{\tabcolsep}{3.5pt}
\resizebox{\textwidth}{!}{%
\begin{tabular}{@{}lrrrrrrr@{}}
\toprule
Gate Architecture & Params & Val Score $\uparrow$ & AUROC (R/H) $\uparrow$ & AUPRC $\uparrow$ & Rec@1\% / 3\% / 5\% $\uparrow$ & Grasp Rec.\ AUC\\
\midrule
\textbf{Full CTSA (9-token + $H_{\mathrm{tgt}}-H_\pi$)} & 1.71M & $\mathbf{+25.4\pm1.7}$ & $\mathbf{0.9740\pm0.0095}$ & $\mathbf{0.7724}$ & \textbf{82.4 / 84.3 / 87.3\%} & 0.9856\\
CTSA w/o comparative readout ($H_{\mathrm{mean}}$) & 1.71M & $+20.9\pm3.9$ & $0.9181\pm0.0324$ & $0.6829$ & 68.7 / 73.5 / 77.5\% & 0.9946\\
Geo + 7D Sem-Cosine MLP (41D) & 244K & $+14.1\pm1.2$ & $0.8951\pm0.0063$ & $0.4917$ & 39.2 / 56.9 / 62.7\% & 1.0000\\
Geometry-only MLP (34D, zero vision/sem) & 237K & $+12.2\pm1.6$ & $0.8792\pm0.0251$ & $0.3528$ & 23.5 / 44.1 / 51.0\% & 1.0000\\
Geometry-only Wide MLP (34D, capacity ctrl) & 880K & $+11.0\pm0.5$ & $0.8727\pm0.0241$ & $0.3229$ & 20.6 / 42.2 / 48.0\% & 1.0000\\
\bottomrule
\end{tabular}}
\end{table*}

Table~\ref{tab:app_ctsa_ablation} dissects why cross-temporal visual-semantic alignment drives pre-grasp selectivity on unseen scenes. Stripping all visual/action tokens and all 7 PaliGemma cosine features collapses target-redirection recall at $\le 1\%$ harm FPR by $3.5\times$ (82.4\% to 23.5\%) and cuts AUPRC by more than half (0.7724 to 0.3528). Increasing the geometry-only MLP's parameter count by a factor of $3.7$ (237K to 880K) yields no improvement, leaving the selectivity gap intact. Adding back the 7 scalar semantic cosines partially recovers performance (39.2\% at 1\% FPR) but still trails dense token interaction, and replacing the explicit comparative readout $H_{\mathrm{tgt}}-H_\pi$ with non-comparative mean pooling at fixed parameter count drops AUROC from 0.9740 to 0.9181. Geometry alone achieves near-perfect discrimination for grasp recovery, where gripper-closure kinematics provide a direct cue for an unsuccessful grasp.

\FloatBarrier
\section{Implementation Details}
\label{app:impl}

We summarize the locked execution scope, geometric triggers, CTSA acceptance thresholds, and bounded Cartesian servo budgets used across all experiments without per-task tuning.

\paragraph{Task scope and asynchronous grounding.}
Single-shot grounding at $\tau=0$ runs on open pick-and-place episodes; multi-stage (\texttt{LIBERO-10}), articulated, enclosed, and pushing tasks remain entirely under the frozen VLA policy. The frozen VLM (\texttt{Qwen3.8-27B}, temperature $0.0$, max 150 tokens) predicts normalized target and destination bounding boxes, support types, and grasp types (\texttt{rim} or \texttt{center}), back-projected through the calibrated third-person camera onto support-conditioned height planes.

\paragraph{Steering triggers, CTSA gates, and execution budgets.}
We index the three steering operations as $k=1$ (target redirection), $k=2$ (destination redirection), and $k=3$ (grasp recovery), checked at every 5-step chunk boundary in priority order $k=1 > k=3 > k=2$:
\begin{itemize}
    \item \textbf{Target redirection:} Triggered before the first gripper closure ($t-\tau \ge 15$) when 10-step planar motion diverges from $p_{\mathrm{tgt}}$ ($>58^\circ$ at $d_{xy}>13.0$\,cm for two checks, or $>80^\circ$ at $d_{xy}>14.5$\,cm) or when descending far off target ($z < z_{\mathrm{tgt}}+7.2$\,cm, $d_{xy}>12.5$\,cm). Accepted by CTSA when $(\hat{u}_1 > 0.00, \hat{r}_1 > 0.30, \hat{h}_1 < 0.20)$, with target refinement clipped to $\pm 2$\,cm per planar axis. Max budget: 50 steps (once per episode, 15-step cooldown).
    \item \textbf{Grasp recovery:} Triggered after lift onset when commanded closure yields finger gap $\le 2.6$\,mm for two consecutive checks. Accepted by CTSA when $(\hat{u}_3 > 0.40, \hat{r}_3 > 0.35, \hat{h}_3 < 0.08)$. Max budget: 45 steps (at most twice per episode, 20-step cooldown).
    \item \textbf{Destination redirection:} Triggered after grasp and lift when $d_{xy}^{\mathrm{dst}} > 11.0$\,cm with heading error $>65^\circ$ or sustained stall ($d_{xy}^{\mathrm{dst}} > 16.0$\,cm, $\ge 45$ carry steps, net progress $<4.0$\,cm), skipping tall slender targets on racks. Max budget: 110 steps (once per episode, 20-step cooldown).
\end{itemize}

\paragraph{Tightened geometric heuristic baseline.}
The \emph{Tuned heuristic (no CTSA)} controller in Table~\ref{tab:s2ablation} disables CTSA entirely (zero CTSA invocations) and removes grasp recovery, while retaining the identical destination-redirection rules and substantially tightening pre-grasp target-redirection triggers. Specifically, it eliminates both the single-chunk large-angle divergence trigger and the single-check low-descent trigger, and fires target redirection only under one of two persistence-checked conditions within the approach window ($15 \le t-\tau \le 65$ for heading divergence): (i) 10-step cumulative planar displacement magnitude $\ge 2.4$\,cm (up from $2.0$\,cm), heading error $>75^\circ$ (up from $58^\circ$), planar distance $d_{xy} > 16.0$\,cm (up from $13.0$\,cm), and planar distance increasing by $>0.8$\,cm per 5-step chunk check (up from $0.5$\,cm) for $\ge 3$ consecutive 5-step chunks (up from $\ge 2$); or (ii) low off-target descent with $z < z_{\mathrm{tgt}} + 5.5$\,cm, $d_{xy} > 15.5$\,cm, and either 10-step planar displacement $<1.2$\,cm or heading error $>60^\circ$ for $\ge 2$ consecutive 5-step chunks. The \emph{Destination-only (no CTSA)} controller disables CTSA, target redirection, and grasp recovery, executing only destination redirection.

\paragraph{Geometry-only learned gate baseline.}
The \emph{Geometry-only gate (34D MLP)} in Table~\ref{tab:s2ablation} strips all PaliGemma visual tokens, action-expert hidden tokens, and all seven semantic cosine-similarity terms from $g_t$, retaining strictly the 34-D pure geometric, kinematic, gripper, and timing vector. It uses a 3-layer LayerNorm--GELU MLP (hidden dimension 192, dropout $0.25$, 237,492 parameters) with a skip-concatenated readout feeding the identical four prediction heads, trained on the exact same 1,522 LIBERO-90 examples, loss, weighted sampler, and 4-scene validation sweep ($\mathrm{TP}-1.8\,\mathrm{FP}$, locking $(\alpha_1, \beta_1, \gamma_1) = (0.00, 0.60, 0.30)$ and $(\alpha_3, \beta_3, \gamma_3) = (0.00, 0.25, 0.15)$; seed 42). At evaluation time, visual feature extraction is disabled entirely.

\paragraph{CTSA architecture and training.}
CTSA has 1,713,122 trainable parameters (2-layer Pre-Norm Transformer, $D=192$, 4 heads, $d_{\mathrm{ff}}=576$, GELU, dropout $0.25$ in training and $0.0$ at evaluation). It is trained for 45 epochs with AdamW ($\text{lr}=3\times 10^{-4}$, weight decay $2\times 10^{-2}$, cosine schedule, batch size 64, seed 42) exclusively on 1,522 LIBERO-90 counterfactual examples from 13 scenes and calibrated on 529 examples from 4 disjoint LIBERO-90 scenes (Table~\ref{tab:app_ctsa_data}).

\begin{table*}[htbp]
\centering
\caption{\textbf{CTSA architecture parameter breakdown (1,713,122 trainable parameters) and LIBERO-90 counterfactual dataset statistics (2,051 examples across 396 episodes, 59 tasks, and 17 scenes).} Validation uses four completely disjoint scenes (\texttt{KITCHEN\_SCENE1}, \texttt{KITCHEN\_SCENE5}, \texttt{LIVING\_ROOM\_SCENE2}, \texttt{LIVING\_ROOM\_SCENE6}).}
\label{tab:app_ctsa_data}
\small
\setlength{\tabcolsep}{3.5pt}
\begin{minipage}[t]{.48\textwidth}
\centering
\textbf{(a) Exact trainable parameter count}\par\smallskip
\resizebox{\linewidth}{!}{%
\begin{tabular}{@{}lrr@{}}
\toprule
Submodule & Params & Share\\
\midrule
\texttt{vis\_proj} ($2048\to192\to192$, 2$\times$LN) & 434,944 & 25.39\%\\
\texttt{act\_proj} ($1024\to192$, 2$\times$LN) & 199,232 & 11.63\%\\
\texttt{geo\_proj} ($41\to192\to192$, LN) & 45,504 & 2.66\%\\
\texttt{role\_emb} + \texttt{cls\_token} & 1,920 & 0.11\%\\
2-layer Transformer ($D{=}192,4\text{H},d_{\mathrm{ff}}{=}576$) & 741,888 & 43.31\%\\
\texttt{head\_norm} (LN 425) & 850 & 0.05\%\\
\texttt{util\_head} ($425\to192\to4$) & 82,564 & 4.82\%\\
\texttt{rescue\_head} ($425\to192\to3$) & 82,371 & 4.81\%\\
\texttt{harm\_head} ($425\to192\to3$) & 82,371 & 4.81\%\\
\texttt{delta\_p\_head} ($425\to96\to6$) & 41,478 & 2.42\%\\
\midrule
\textbf{Total trainable (CTSA)} & \textbf{1,713,122} & \textbf{100.00\%}\\
\bottomrule
\end{tabular}}
\end{minipage}\hfill
\begin{minipage}[t]{.49\textwidth}
\centering
\textbf{(b) LIBERO-90 counterfactual labels (Train / Val)}\par\smallskip
\resizebox{\linewidth}{!}{%
\begin{tabular}{@{}lrrrr@{}}
\toprule
Operation & Rescue ($+1$) & Neutral ($0$) & Harm ($-1$) & Total\\
\midrule
Pass ($k{=}0$) & --- & 371 / 134 & --- & 505\\
Target ($k{=}1$) & 118 / 34 & 339 / 125 & 364 / 133 & 1,113\\
Dest.\ ($k{=}2$) & 14 / 2 & 89 / 28 & 76 / 23 & 232\\
Recovery ($k{=}3$) & 19 / 6 & 35 / 13 & 97 / 31 & 201\\
\midrule
\textbf{Total} & \textbf{151 / 42} & \textbf{834 / 300} & \textbf{537 / 187} & \textbf{2,051}\\
\bottomrule
\end{tabular}}
\par\medskip
\footnotesize\raggedright
\textbf{Training details:} Weighted random sampling ($3,044$ samples/epoch, batch size 64), Gaussian feature noise $\mathcal{N}(0, 0.08^2)$ on normalized $g_t$, gradient clipping at 1.0, $\beta{=}0.25$ for utility SmoothL1, BCE \texttt{pos\_weight} of $1.6$ (rescue) and $1.3$ (harm), and validation threshold selection maximizing $\text{TP} - 1.8\,\text{FP}$ on the four held-out LIBERO-90 scenes.
\end{minipage}
\end{table*}

\paragraph{Feature vector $g_t$ (41-D).}
The standardized vector $g_t\in\mathbb{R}^{41}$ concatenates six feature groups: relative 3D target/destination offsets and heights (9-D), planar heading alignment toward target and destination (4-D), view- and height-invariant relative image offsets and distance ratio (6-D), gripper gap, 5-step gap delta, proposed action, and finite-difference velocity (9-D), execution state flags including anchor age $(t-\tau)/100$ and minimum target distance (6-D), and seven PaliGemma visual--language cosine-similarity terms (six raw cosines plus target-vs.-intent language margin, 7-D).

\par\medskip\noindent\begin{minipage}{\linewidth}
\textbf{VLM grounding schema.}\hspace{1em}The VLM receives a single $512\times512$ JPEG initial third-person frame with thinking mode disabled (\texttt{temperature=0.0}, \texttt{max\_tokens=150}) and outputs a fixed JSON payload with coordinates normalized to $[0, 1000]$:
{\raggedright\footnotesize\texttt{\{"target": \{"bbox\_2d": [x1,y1,x2,y2], "grasp\_type": "rim"|"center", "support": ...\}, "dest": \{"bbox\_2d": [x1,y1,x2,y2], "support": ...\}\}}.\par}
\end{minipage}\par

\paragraph{Live serving configuration and delivery-timing analysis.}
Table~\ref{tab:app_live_timing} summarizes how asynchronous VLM delivery timing governs stage-level steering across the 240 matched Position and Task episodes (156 eligible for single-shot grounding). Reducing median VLM latency from 3.44\,s (Live 27B) to 1.57\,s (Live 9B) raises arrival within 30 steps from 7.69\% to 100\%, unlocking pre-grasp target redirections (2 to 11, reproducing the 7 rescues and zero harms of the controlled step-15 9B reference) and lifting live success to 52.92\%. Under the 11.12\,s shared-server contention stress test (median arrival at step 96), \sys{} maintains non-blocking execution and shifts steering cleanly to the transport stage: 42 of 43 intervened episodes trigger destination redirection, accounting for all 7 rescues (7/2 intervened R/H) and reaching 49.17\%---closely matching the step-100 controlled delay point (49.25\%) and Figure~\ref{fig:systems}b.

\begin{table}[htbp]
\centering
\caption{\textbf{Effect of live VLM delivery timing on selective steering (240 matched Position and Task episodes).} Both VLMs are served in BF16 with two-way tensor parallelism on NVIDIA A800 GPUs under single-robot asynchronous execution; Shared 27B runs four concurrent workers against a shared single-GPU eager vLLM server. Measured mean (max) critical-path VLM wait is 0.010\,ms (0.060\,ms) for Live 9B and 0.023\,ms (0.105\,ms) for Live 27B (0.0\,s logged for Shared 27B).}
\label{tab:app_live_timing}
\small
\setlength{\tabcolsep}{6pt}
\renewcommand{\arraystretch}{1.06}
\begin{tabular}{@{}lrrr@{}}
\toprule
Metric & Live 9B & Live 27B & Shared 27B\\
\midrule
Median VLM latency (s) & 1.57 & 3.44 & 11.12\\
P95 VLM latency (s) & 1.61 & 4.11 & 13.65\\
Median arrival step & 16 & 33 & 96\\
Arrival $\le 30$ steps & 100\% & 7.69\% & 2.56\%\\
Arrival $\le 60$ steps & 100\% & 99.36\% & 2.56\%\\
Returned / Eligible & 156/156 & 156/156 & 140/156\\
\midrule
Target redirections & 11 & 2 & 1\\
Destination redirections & 30 & 25 & 42\\
Grasp recoveries & 0 & 1 & 0\\
Intervened R/H & 16/1 & 12/3 & 7/2\\
VLM wait (s/ep.) & 0.0 & 0.0 & 0.0\\
Success (\%) & \textbf{52.92} & 50.00 & 49.17\\
\bottomrule
\end{tabular}
\end{table}

\FloatBarrier
\section{Limitations and Future Work}
\label{app:limitations}
Because CTSA arbitrates over candidate anchors rather than replacing upstream perception, systematic visual grounding errors under severe object appearance shifts can still induce harmful interventions; incorporating calibrated VLM uncertainty or multi-view grounding is a direct next step. In addition, our current instantiation issues a single initial grounding query for open pick-and-place tasks and relies on state-conditioned geometry during transport. Extending speculative steering with adaptive re-grounding for dynamically evolving scenes and multi-stage manipulation, as well as applying learned risk gating uniformly across all execution stages, remains an important direction for future work. Physical robot validation is currently underway and will be included in an upcoming revision.

\end{document}